\documentclass[letterpaper]{article} 
\usepackage{aaai2027}  
\usepackage[hyphens]{url}  
\usepackage{graphicx} 
\usepackage{natbib}  
\usepackage{caption} 
\usepackage{algorithm}
\usepackage{algorithmic}

\usepackage{amssymb}
\usepackage{amsmath}
\usepackage[table]{xcolor}
\usepackage{multirow}
\usepackage{pifont}
\newcommand{\cmark}{\ding{51}} \newcommand{\xmark}{\ding{55}}

\usepackage{booktabs}

\title{RECON: A \textbf{R}ecover-and-\textbf{C}onvert \textbf{N}etwork for RGBT Tiny Object Detection}

\author{
    Peiran Peng\textsuperscript{\rm 1},
    Zhenghao Hu\textsuperscript{\rm 1,\rm 2},
    Shiqi Huang\textsuperscript{\rm 3},
    Haolin Song\textsuperscript{\rm 1,\rm 2},
    Runqin Xu\textsuperscript{\rm 1},
    Pin Lv\textsuperscript{\rm 1}\corresponding
}

\affiliations{
    \textsuperscript{\rm 1}Institute of Automation, Chinese Academy of Sciences, Beijing, China\\
    \textsuperscript{\rm 2}School of Artificial Intelligence, University of Chinese Academy of Sciences, Beijing, China\\
    \textsuperscript{\rm 3}University College London, London, United Kingdom\\
    \{peiran.peng, huzhenghao2026, songhaolin2024, runqin.xu, pin.lv\}@ia.ac.cn,
    shiqi.huang@ucl.ac.uk
}

\begin{document}

\maketitle

\begin{abstract}
Round-the-clock wide-area surveillance often requires detecting targets only a few pixels wide under varying illumination, motivating paired visible--thermal (RGBT) sensing.
On a size-stratified benchmark, pooled AP can conceal whether an improvement delivers \emph{consistent gains} across size bins or merely \emph{redistributes} accuracy among them.
In RGBT detectors, recovering detail attenuated by downsampling and deciding how much each stream should be trusted are often coupled in a single cross-modal module, whose placement is typically inherited from architectural convention.
For such tiny targets, the two roles are better addressed at different locations: recoverable evidence is concentrated in shallow, high-resolution stages, whereas modality contributions can be modeled when the streams are combined.
We therefore propose RECON, a \textbf{RE}cover-and-\textbf{CO}nvert \textbf{N}etwork that assigns these roles to two dedicated steps.
Cross-Modal Spatial-Frequency Enhancement recovers attenuated detail after every backbone stage, selecting spatial kernels per channel and spectral transforms per frequency bin under joint bimodal guidance.
Modality-Aware Residual Fusion then converts the recovered evidence at each merge by jointly recalibrating channels and learning spatially varying modality contributions.
Both components are introduced through zero-initialized residual paths, preserving the baseline function at initialization.
RECON reaches $48.2$ AP$^{s}$ on RGBT-Tiny and achieves $57.4$ AP$_{50}$ on RGBTDronePerson.
It achieves strong performance across four RGBT benchmarks, covering both tiny-object and general-scale detection scenarios.
\end{abstract}

\begin{links}
    \link{Code}{https://github.com/Troy-peng-0327/RECON-release}
\end{links}

\section{Introduction}
\label{sec:intro}

\begin{figure}[t]
\centering
\includegraphics[width=\linewidth]{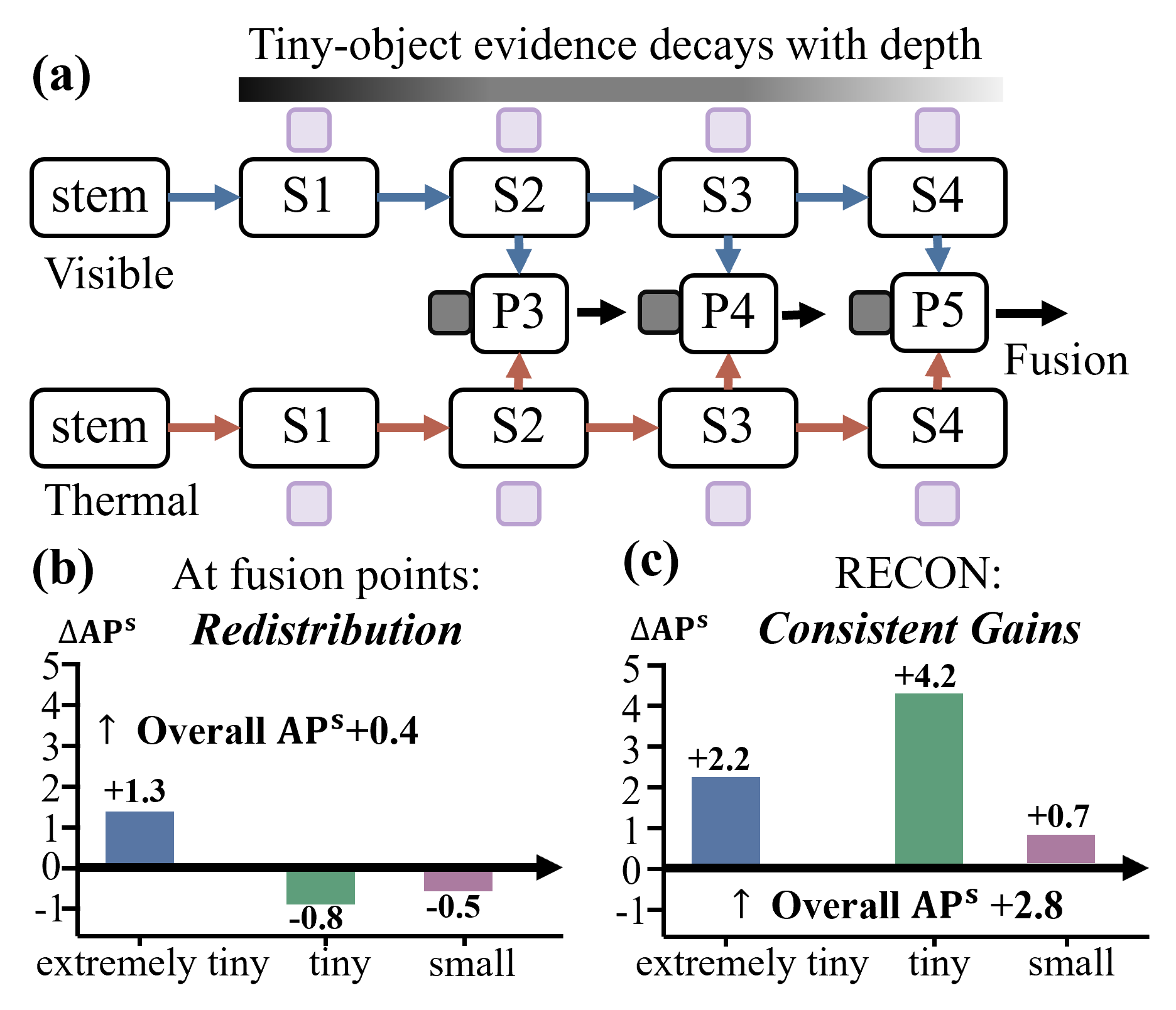}
\caption{{Parameter-matched recovery, two size profiles.}
{(a)}~With MARF fixed, a parameter-matched CoSFE is placed either after the four backbone stages (purple; RECON) or at the three fusion points (gray).
{(b,\,c)}~Per-bin $\Delta$AP$^{s}$ relative to the same concatenation baseline under a shared single-seed protocol.
The et, t, and s bins together contain about $98\%$ of the test instances.
Fusion-point recovery yields a mixed-sign profile and an overall gain of $+0.4$ AP$^{s}$, whereas backbone-stage recovery yields positive gains across all three bins and an overall gain of $+2.8$ AP$^{s}$.}
\label{fig:teaser}
\end{figure}

Round-the-clock wide-area perception, spanning applications from search and rescue to security and traffic monitoring, often requires detecting targets only a few pixels wide under varying illumination, motivating paired visible--thermal (RGBT) sensing.
The RGBT-Tiny benchmark~\cite{rgbttiny} provides a controlled evaluation of this challenge by stratifying accuracy into five size bins (et/t/s/m/l), ranging from extremely tiny ($\le 8\times8$\,px) to large, with $83.4\%$ of its instances falling into the two smallest bins.
We denote its SAFit-based average precision by AP$^{s}$ throughout.
Relative to a fixed baseline, the per-bin changes form a size profile that cannot be revealed by pooled AP alone: a mixed-sign profile indicates \emph{redistribution}, whereas non-negative changes across the reported bins indicate \emph{consistent gains}, meaning that the overall improvement does not come at the expense of another reported bin.

Existing remedies operate through either supervision or network design.
Training-signal methods reweight supervision toward small instances~\cite{snip2018,nwdloss2021,rfla,dcfl2024,qfdet}, but do not restore feature evidence that has already been attenuated.
Network-side methods act directly on feature representations: high-resolution heads~\cite{p2ref,querydet} introduce finer detection levels, while cross-modal modules~\cite{icafusion,c2former,fd2net} exchange information between the two streams.
However, the placement of these network-side mechanisms is typically inherited from architectural convention rather than determined by where tiny-target evidence remains usable.

We therefore begin by measuring where such evidence remains usable (Sec.~\ref{sec:analysis}).
Tiny-target evidence is strongest in shallow, high-resolution stages, while its higher-frequency components attenuate rapidly with depth~\cite{lin2017fpn,xiao2025fbrt}.
Its spectral contribution is also size-selective: removing one input band reduces the extremely-tiny bin by $8.4$ AP$^{s}$ but the medium bin by only $0.1$, whereas removing the adjacent lower-frequency band reduces them by $9.2$ and $9.7$, respectively.
These observations motivate early recovery and adaptive, rather than uniformly fixed, spatial-frequency processing.
Recovery alone, however, does not determine how the restored cues should enter the fused representation.
When useful evidence is concentrated in one modality, a conventional merge without input-dependent modality weighting may dilute it with less useful information from the other stream.
Modality contributions are therefore most directly modeled at the merge.

Guided by these observations, we propose RECON (\textbf{RE}cover-and-\textbf{CO}nvert \textbf{N}etwork), which assigns recovery and arbitration to two dedicated steps.
Cross-Modal Spatial-Frequency Enhancement (CoSFE) is attached after every backbone stage and, under joint bimodal guidance, selects among square and strip kernels per channel and among learned spectral filters per frequency bin.
Modality-Aware Residual Fusion (MARF) then converts the recovered evidence at each merge by jointly recalibrating the channels of the two streams and learning spatially varying modality contributions, while retaining the original concatenation path.

Both modules are grafted onto a shared two-stream RT-DETR baseline~\cite{rtdetr} through zero-initialized residual paths, thereby preserving the baseline function at initialization and enabling controlled component-wise comparisons.
Their complementary roles are reflected in the size-stratified results: recovery already brings the extremely-tiny and small bins to the levels reached by the full model, with conversion providing no further gain in these bins, whereas the tiny bin gains $0.6$ and $0.9$ points from the two steps in isolation and $3.0$ points when they are combined.
Placement, not just presence, is decisive: with parameters matched and fusion unchanged, moving recovery to the conventional fusion points costs $2.4$ AP$^{s}$ and leaves the profile mixed in sign (Fig.~\ref{fig:teaser}).

Our contributions are threefold:
\begin{itemize}
\item We characterize tiny-object improvements using per-bin delta profiles, show that recoverable evidence is concentrated in shallow stages and exhibits size-dependent spectral selectivity, and demonstrate through controlled comparisons that recovery placement determines whether the resulting profile is consistent or mixed in sign.
\item We propose RECON, which performs recovery inside the backbone through cross-modally guided spatial and spectral selection, and performs conversion at each merge through joint channel recalibration and spatially varying modality contribution weighting.
\item RECON reaches $48.2$ AP$^{s}$ on RGBT-Tiny, outperforming our two-stream baseline by $2.8$ points, while achieving the best performance among the compared methods on four RGBT benchmarks with a ResNet-50 backbone.
\end{itemize}

\section{Related Work}
\label{sec:related}

\paragraph{Tiny object detection.}
Existing remedies operate through either supervision or network design.
One line operates on the training signal through scale-normalized training~\cite{snip2018}, size-sensitive measures that replace IoU~\cite{nwdloss2021}, and label assignment strategies that provide tiny instances with more positive samples~\cite{rfla,dcfl2024}.
These approaches modify what the optimization process emphasizes rather than directly recovering evidence attenuated during representation learning.
Another line operates on the network representation: feature pyramids aggregate information across levels~\cite{lin2017fpn}, high-resolution heads detect from finer feature maps~\cite{p2ref,querydet}, and frequency-domain methods reweight spectral responses~\cite{hsfpn2025,set2025}; at the operator level, our spatial-frequency design is related to selective kernel mechanisms~\cite{sknet2019,lsknet2023} and learned spectral filtering~\cite{fcanet2021,gfnet2021,ffc2020}.
However, the placement of these network-side mechanisms is often determined by architectural convention rather than explicit measurements of where tiny-object evidence remains usable.
We instead analyze evidence preservation across stages and perform recovery at the identified backbone locations, keeping the standard stride schedule and three pyramid levels.

\paragraph{RGBT object detection.}
RGBT detectors exploit complementary visible and thermal information, allowing objects that are weak in one modality to be enhanced by the other.
Fusion strategies range from global illumination-aware weighting~\cite{uacmdet} and attention-based interaction~\cite{icafusion,c2former} to frequency-domain exchange~\cite{fd2net,wavemamba2025}.
For tiny-object benchmarks, QFDet~\cite{qfdet}, COXNet~\cite{coxnet}, and IM-CMDet~\cite{imcmdet2025} further introduce quality-aware assignment, cross-layer alignment, and intra-modal enhancement, respectively.
In these approaches, feature enhancement and cross-modal interaction are often integrated into the same modules, whose placement is not necessarily guided by measurements of where tiny-target evidence remains usable.
Moreover, modality contributions are often learned implicitly during fusion, rather than being explicitly modeled as spatially varying weights.
RECON instead separates feature recovery from modality conversion, placing the former inside the backbone and the latter at the fusion points.
Both components are introduced through zero-initialized residual paths~\cite{rezero2021,controlnet2023}, preserving the baseline function at initialization.

\begin{figure}[t]
\centering
\includegraphics[width=\linewidth]{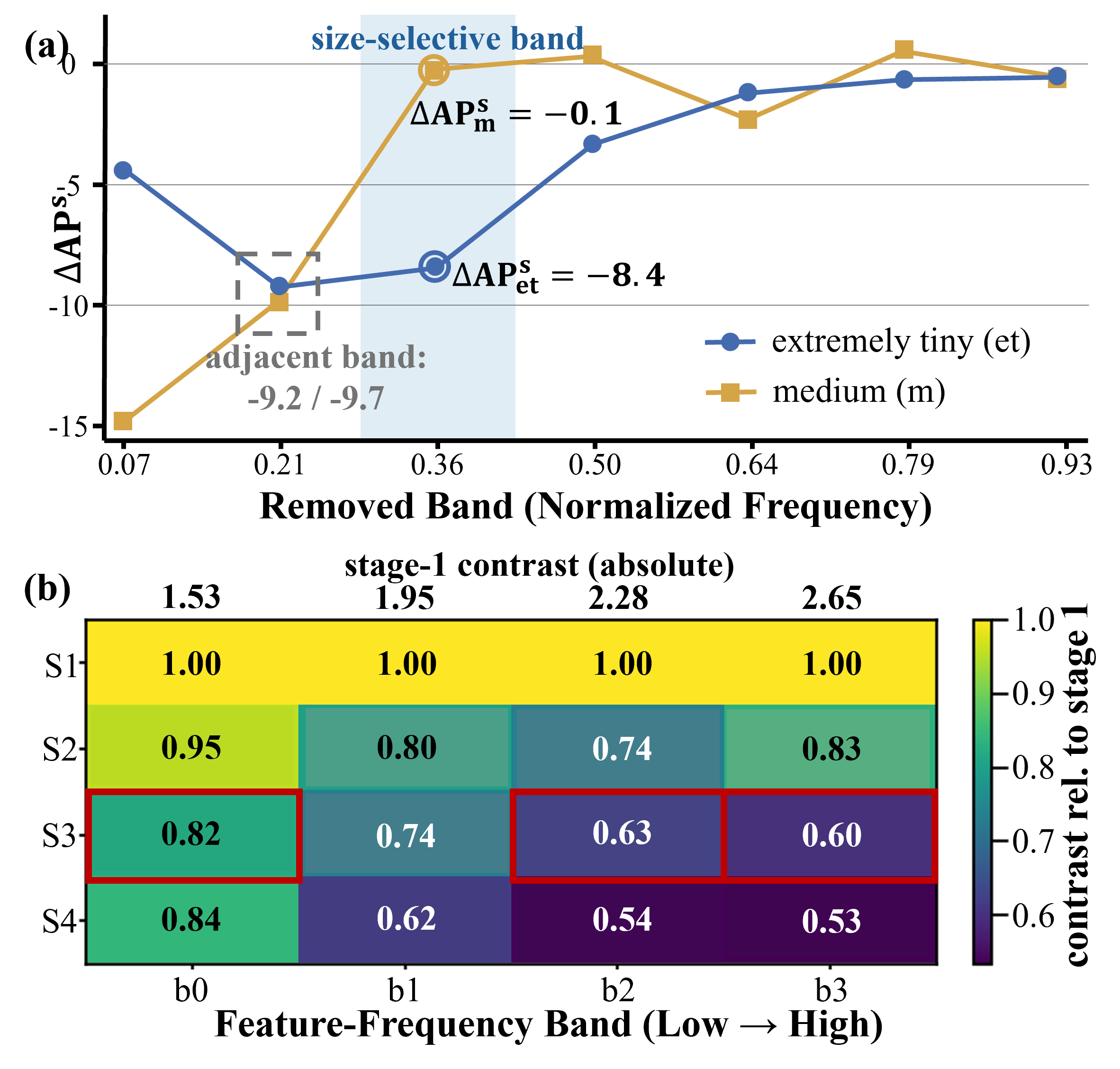}
\caption{{Tiny-object evidence across frequency and depth.}
Measurements are performed on the trained concatenation baseline.
\textbf{(a)}~Input-frequency knockout, obtained by removing one radial band at a time before evaluating the frozen detector.
The shaded band exhibits size-selective effects, whereas the adjacent lower-frequency band affects $et$ and $m$ similarly.
The $t$ and $s$ bins show trends similar to $et$ and are omitted for clarity.
\textbf{(b)}~Target-to-background contrast across backbone stages S1--S4 and four feature-frequency bands, normalized by the stage-1 value of each band.
Red boxes mark the stage-3 comparisons discussed in the text.}
\label{fig:diagnosis}
\end{figure}

\section{Where Tiny-Object Evidence Survives}
\label{sec:analysis}

Before designing a remedy, we investigate where tiny-target evidence remains usable inside a two-stream detector.
All measurements in this section are performed on a trained two-stream RT-DETR with channel-concatenation fusion, which serves as the baseline for all controlled comparisons in this paper.
The model is evaluated on RGBT-Tiny with frozen parameters, following the protocol in Sec.~\ref{sec:setup}.

\paragraph{What recovery should preserve.}
Figure~\ref{fig:diagnosis}(a) partitions both input spectra into seven radial bands and removes each band individually before evaluating the frozen detector.
One mid-frequency band is strongly size-selective: removing it decreases the extremely-tiny bin by $8.4$ AP$^{s}$ but affects the medium bin by only $0.1$.
The adjacent lower-frequency band shows a different pattern, reducing the two bins by $9.2$ and $9.7$ points, respectively, while the lowest band affects the medium bin more strongly than the extremely-tiny bin.
The sensitivity to different spectral bands therefore varies with target size, motivating adaptive selection among learned spectral candidates rather than a single size-agnostic spectral emphasis (Sec.~\ref{sec:cosfe}).

\paragraph{Where recovery should act.}
Figure~\ref{fig:diagnosis}(b) tracks target-to-background contrast for tiny instances across backbone stages and feature-frequency bands.
The two highest-frequency bands provide the strongest target contrast at stage~1, yet by stage~3 they retain only $63\%$ and $60\%$ of their initial contrast, compared with $82\%$ for the lowest-frequency band.
The higher-frequency components that are most discriminative at the shallowest stage thus exhibit faster contrast attenuation with depth, suggesting that recovery should be performed inside the backbone before further downsampling.

\paragraph{Why recovery alone is not enough.}
The two sensors provide partial and complementary evidence for the same target~\cite{rgbttiny}; consequently, the transform selected for one stream can benefit from contextual information in the other.
The same asymmetry can persist after recovery: useful evidence may still be concentrated in one stream, so plain concatenation, which does not explicitly model spatially varying modality contributions, may dilute useful evidence at the merge.
We therefore condition recovery jointly on both modalities and explicitly model their local contributions at the merge.
Both choices are evaluated through controlled ablations in Sec.~\ref{sec:ablation}.

\begin{figure*}[t]
\centering
\includegraphics[width=\textwidth]{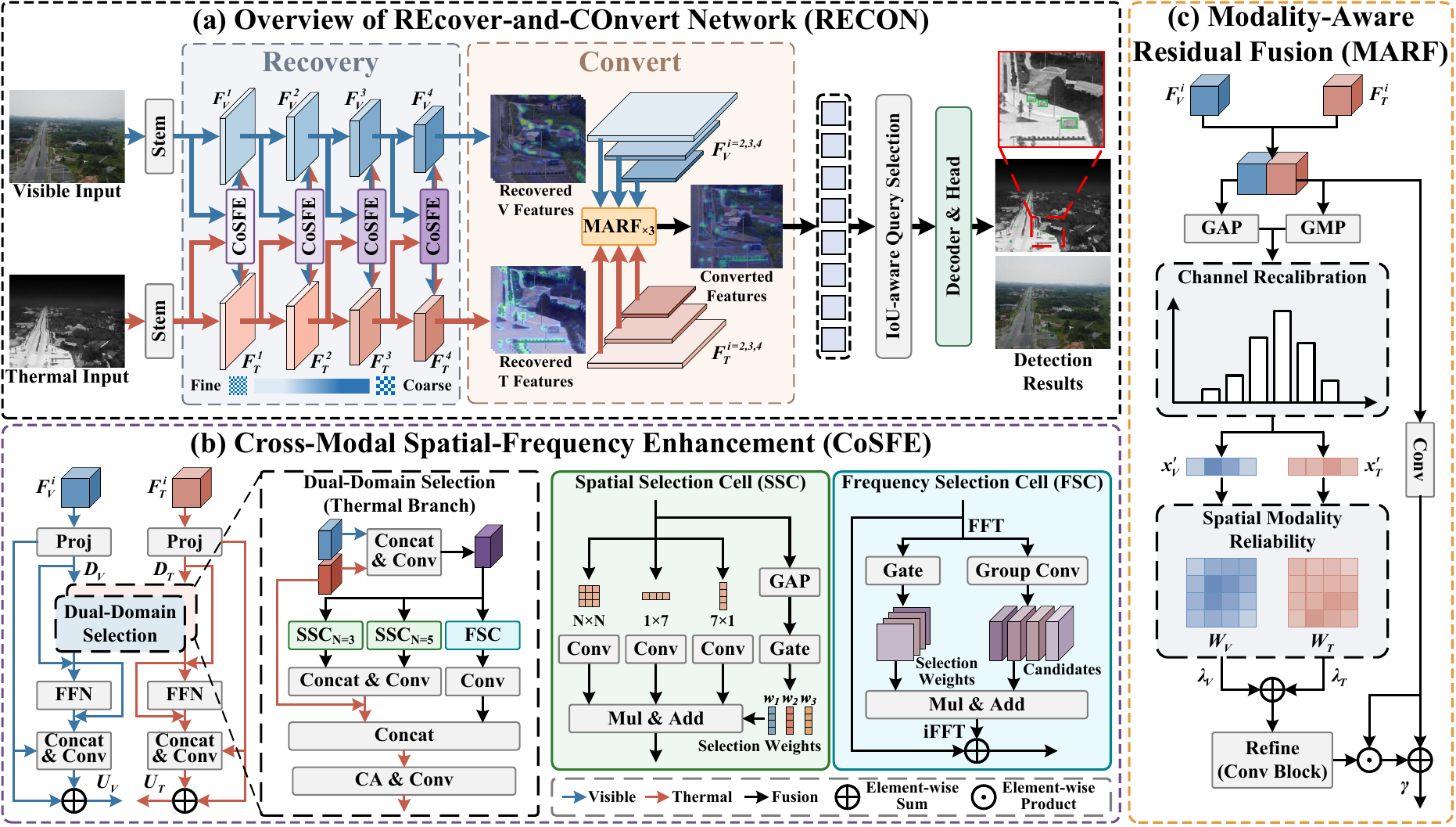}
\caption{{Overview of RECON.}
{(a)}~Recovery acts inside the two backbones, conversion at the three merges.
{(b)}~CoSFE: shared cross-modal guidance, followed by per-stream dual-domain selection over spatial kernels and spectral transforms.
{(c)}~MARF: joint channel recalibration and spatial modality gating form the modality-aware residual, which is added to the concatenation path through a zero-initialized gate.}
\label{fig:arch}
\end{figure*}

\section{Method}
\label{sec:method}

Sec.~\ref{sec:analysis} motivates the separation of two jobs: recovering attenuated feature evidence and modeling modality contributions where the two streams are merged.
RECON assigns them to two components, both grafted through zero-initialized residual paths so that the baseline function is preserved at initialization.
Cross-Modal Spatial-Frequency Enhancement (CoSFE) recovers attenuated evidence after each backbone stage, and Modality-Aware Residual Fusion (MARF) converts it into the fused representation at each merge.

\subsection{Recover: Cross-Modal Spatial-Frequency Enhancement}
\label{sec:cosfe}

\begin{table*}[t]
\centering
\small
\setlength{\tabcolsep}{6pt}
\begin{tabular}{@{}l|l|r|ccc|ccccc|c@{}}
\toprule
\multirow{2}{*}{Method} & \multirow{2}{*}{Backbone} & \multirow{2}{*}{Params}
 & \multicolumn{3}{c|}{Overall} & \multicolumn{5}{c|}{AP$^{s}$ by size bin} & \multirow{2}{*}{AR$^{s}$} \\
\cmidrule(lr){4-6}\cmidrule(lr){7-11}
 & & & AP$^{s}$ & AP$^{s}_{50}$ & AP$^{s}_{75}$ & et & t & s & m & l & \\
\midrule
\multicolumn{12}{c}{\emph{Unimodal detectors (Thermal input)}} \\
\midrule
Faster R-CNN~\shortcite{fasterrcnn}        & ResNet-50  & 41.2M  & 29.5 & 43.0 & 36.2 & 21.9 & 35.2 & 45.0 & 41.4 & 80.0 & 36.4 \\
RetinaNet~\shortcite{retinanet}            & ResNet-50  & 36.2M  & 19.3 & 32.4 & 21.7 & 15.4 & 21.4 & 33.8 & 35.7 & 80.0 & 35.1 \\
TOOD~\shortcite{tood}                      & ResNet-50  & \textbf{31.8M}  & 27.9 & 42.3 & 32.0 & 22.1 & 27.9 & 47.9 & 27.7 & 70.0 & 38.9 \\
Deformable DETR~\shortcite{deformabledetr} & ResNet-50  & 39.8M  & 28.0 & 44.2 & 32.7 & 21.4 & 31.6 & 48.1 & 37.6 & 70.0 & 38.8 \\
CO-DETR~\shortcite{codetr}                 & ResNet-50  & 65.2M  & 35.0 & 49.9 & 42.3 & 25.0 & 40.1 & 51.2 & 48.8 & {\textbf{100.0}} & 49.1 \\
DiffusionDet~\shortcite{diffusiondet}      & ResNet-50  & 151.0M & 36.9 & 53.4 & 44.1 & 29.5 & 39.9 & 57.5 & 46.7 & \underline{90.0} & 50.8 \\
DINO~\shortcite{dino}                      & ResNet-50  & 97.7M  & 34.0 & 50.6 & 41.0 & 25.7 & 37.0 & 53.0 & 44.4 & 80.0 & 48.4 \\
QueryDet$^{\dagger}$~\shortcite{querydet}  & ResNet-50  & 39.4M  & 25.1 & 39.4 & 30.0 & 19.3 & 31.0 & 40.1 & 21.3 & 40.0 & 39.9 \\
RFLA$^{\dagger}$~\shortcite{rfla}          & ResNet-50  & 36.3M  & 33.8 & 50.2 & 40.1 & 27.5 & 37.6 & 49.8 & 38.8 & 60.0 & 45.4 \\
C3Det$^{\dagger}$~\shortcite{c3det}        & ResNet-50  & 55.3M  & 11.4 & 16.8 & 13.3 & 0.3  & 8.0  & 48.7 & 45.2 & 80.0 & 13.3 \\
RT-DETR~\shortcite{rtdetr}                 & ResNet-50  & 42.7M  & {43.4} & {60.9} & {52.4} & {32.8} & {46.9} & {62.9} & {56.7} & \underline{90.0} & {59.2} \\
\midrule
\multicolumn{12}{c}{\emph{Multimodal detectors (RGBT input)}} \\
\midrule
UA-CMDet~\shortcite{uacmdet}               & ResNet-50  & 139.2M & 20.0 & 35.0 & 21.4 & 10.8 & 24.1 & 35.0 & 38.5 & 9.7  & 28.5 \\
ProbEn-early~\shortcite{proben}            & ResNet-50  & 60.3M  & 17.0 & 26.8 & 19.4 & 12.3 & 20.2 & 32.3 & 22.2 & 76.7 & 22.2 \\
ProbEn-middle~\shortcite{proben}           & ResNet-50  & 120.6M & 29.3 & 41.0 & 35.9 & 21.8 & 35.3 & 44.1 & 37.5 & 70.0 & 34.0 \\
QFDet$^{\dagger}$~\shortcite{qfdet}        & ResNet-50  & 60.3M  & 33.2 & 50.3 & 39.3 & 24.3 & 37.5 & 50.9 & 40.6 & {\textbf{100.0}} & 43.0 \\
CALNet~\shortcite{calnet}                  & CSPDarknet & 153.6M & 29.4 & 50.7 & 30.7 & 25.0 & 35.7 & 44.7 & 24.9 & 5.2  & 38.2 \\
CMA-Det~\shortcite{cmadet}                 & CSPDarknet & \underline{33.4M}  & 18.4 & 36.0 & 16.6 & 17.1 & 21.4 & 23.1 & 24.6 & 70.0 & 31.0 \\
MDPMFN~\shortcite{mdpmfn}                  & CSPDarknet & --     & 37.8 & --   & --   & 25.6 & 40.8 & 56.4 & 41.1 & 80.0 & --   \\
COXNet$^{\dagger}$~\shortcite{coxnet}      & ResNet-50  & 76.0M  & 35.9 & 51.2 & 42.9 & 26.6 & 40.1 & 58.6 & 46.4 & 70.0 & 48.7 \\
\midrule
Dual RT-DETR (cat)        & ResNet-50  & 77.2M  & \underline{45.4} & \underline{63.1} & \underline{55.2} & \underline{35.0} & \underline{49.9} & \underline{66.2} & \underline{57.8} & \underline{90.0} & \underline{61.9} \\
\rowcolor{gray!12}
\textbf{RECON (ours)}                 & ResNet-50  & 102.1M & \textbf{48.2} & \textbf{67.6} & \textbf{59.1} & \textbf{37.2} & \textbf{54.1} & \textbf{66.9} & \textbf{58.1} & \textbf{100.0} & \textbf{63.1} \\
\bottomrule
\end{tabular}
\caption{{Comparison on the RGBT-Tiny test set} under the SAFit protocol.
The et/t/s/m/l bins follow the benchmark definition, and both unimodal and multimodal methods are evaluated against thermal-frame annotations.
COXNet and RT-DETR are reproduced by us using their official code; all other results are quoted from published results.
``cat'' denotes our two-stream concatenation baseline, and $\dagger$ denotes a tiny-oriented design.}
\label{tab:rgbttiny}
\end{table*}

\paragraph{Stage-Level Grafting.}
Let $F_v^i,F_t^i\in\mathbb{R}^{C_i\times H_i\times W_i}$ be the features after stage $i$.
Entry projections $D_m^i$ reduce both to a working width $d_i$, a stack $\mathcal{B}_i$ of $N_i$ blocks processes them jointly, and zero-initialized exit projections $U_m^i$ write the result back:
\begin{equation}
  F_m^i \leftarrow F_m^i + U_m^i r_m^i,
  \qquad m\in\{v,t\},
  \label{eq:stage}
\end{equation}
where $(r_v^i,r_t^i)=\mathcal{B}_i(D_v^iF_v^i,D_t^iF_t^i)$.
CoSFE therefore preserves the backbone output at initialization and learns a residual correction.
The working widths are $d_i=128,256,384,384$ with $N_i=1,1,1,3$, while $C_i$ grows from $256$ to $2048$, so the enhancement acts on a larger share of the native channels in the shallow stages, where tiny-target contrast is better preserved before attenuation.

\paragraph{Cross-Modal Dual-Domain Selection.}
Within a block, stream features $z_v$ and $z_t$ first form a stream-specific bimodal guidance feature
\begin{equation}
  c_m = \phi_m\big([z_v;z_t]\big),
  \label{eq:guidance}
\end{equation}
where $\phi_m$ is a $1\times1$ convolution mapping $2d_i$ channels to $d_i$.
A spatial and a frequency cell both transform $c_m$ and add their output to $z_m$, so transform selection in either stream uses joint bimodal evidence while the correction written back stays stream-specific.
The two streams share the cell architecture but not its parameters, allowing modality-specific corrections while maintaining the same selection mechanism.

\paragraph{Spatial Selection Cell.}
Writing $c$ for the guidance feature, the spatial cell (SSC) runs two instances $j\in\{1,2\}$ with square-kernel sizes $k_j\in\{3,5\}$, each applying three depthwise candidates $b\in\{k_j\times k_j,\,1\times7,\,7\times1\}$ that mix scales and orientations:
\begin{equation}
  s_j = \sum_b \alpha_{j,b}\odot(K_{j,b}\ast c),
  \label{eq:spatial}
\end{equation}
where $\odot$ denotes element-wise multiplication.
The selection weights $\alpha_j=\operatorname{softmax}_b(W_{\alpha,j}\operatorname{GAP}(c))\in\mathbb{R}^{3\times d_i}$ are per channel and broadcast over positions, with $W_{\alpha,j}$ zero-initialized so that selection starts uniform.
The two instances select independently; their outputs are concatenated, projected to $d_i$ channels, and added to $z_m$.
No activation precedes selection, avoiding additional nonlinear transformation of the input responses.

\paragraph{Frequency Selection Cell.}
The frequency cell (FSC) applies a two-dimensional real FFT $\mathcal{F}$ to $c$ and stacks real and imaginary parts as $S\in\mathbb{R}^{2d_i\times H_i\times W_i'}$, where $W_i'$ is the half-spectrum width.
A grouped $1\times1$ convolution turns $S$ into $G$ candidate modulations $Q_k$, each reading one input group but spanning all channels, while a pointwise projection predicts a distribution $\beta=\operatorname{softmax}_k(w_\beta(S))\in\mathbb{R}^{G\times H_i\times W_i'}$ over candidates at every frequency bin.
The candidates are aggregated bin by bin and transformed back:
\begin{equation}
  f = z_m + \mathcal{F}^{-1}\!\left(\sum_{k=1}^{G}\beta_k\odot Q_k\right),
  \label{eq:freq}
\end{equation}
where $\beta_k$ is broadcast over channels and $\mathcal{F}^{-1}$ regroups the two halves of the aggregated tensor as real and imaginary components.
The projection $w_\beta$ is zero-initialized, so selection again starts uniform.
Unlike prior spectral operators~\cite{gfnet2021,fcanet2021,ffc2020}, FSC builds multiple full-channel candidates and chooses among them independently at each bin.

The spatial and frequency outputs are concatenated, reweighted by channel attention~\cite{senet2018}, projected to $d_i$ channels, and passed through a convolutional feed-forward layer, following the MetaFormer structure~\cite{metaformer2022}.

\subsection{Convert: Modality-Aware Residual Fusion}
\label{sec:marf}

Three MARF instances, one per pyramid level, sit on top of the original concatenation merge and make two decisions explicit: which channels matter, and how much each modality contributes at each location.

\paragraph{Grafted Residual Form.}
With $F_v$ and $F_t$ the CoSFE-enhanced features at one level, the fused representation is
\begin{equation}
  F = \psi\big([F_v;F_t]\big) + \gamma\odot\mathcal{A}(F_v,F_t),
  \label{eq:marf}
\end{equation}
where $\psi$ is the $1\times1$ merge convolution of the concatenation baseline and $\mathcal{A}$ is the modality-aware residual branch.
The channel-wise gate $\gamma$ is zero-initialized, so
Eq.~\eqref{eq:marf} reproduces the baseline fusion at initialization.
Training then learns where and how strongly the residual branch should contribute across pyramid levels and channels.

\paragraph{Residual Branch.}
Inside $\mathcal{A}$, the two inputs are projected to the encoder width, giving $x_v$ and $x_t$.
A joint channel-attention gate, computed from global average and max statistics over their concatenation, recalibrates the channels and yields $x_v'$ and $x_t'$; because the gate sees both streams, each channel weight is conditioned on evidence from both modalities.
A stack of pointwise, depthwise, and pointwise convolutions, followed by a sigmoid, predicts two single-channel spatial modality gates $M_v,M_t\in\mathbb{R}^{1\times H\times W}$, which model spatially varying modality contributions, and the streams are aggregated as
\begin{equation}
  y = \lambda_v\odot\big(M_v\odot x_v'\big) + \lambda_t\odot\big(M_t\odot x_t'\big),
  \label{eq:agg}
\end{equation}
with $\lambda_v,\lambda_t$ learnable channel-wise scales initialized to $0.5$.
The spatial maps adapt to local input conditions while the channel scales capture persistent differences between the modalities, and because both maps are predicted jointly, the contribution assigned to either stream depends on evidence from both.
Finally $y$ is refined by a lightweight convolutional block and projected to form $\mathcal{A}(F_v,F_t)$, leaving the concatenation path intact so that MARF learns only the input-dependent correction.

\section{Experiments}
\label{sec:experiments}

\subsection{Experimental Settings}
\label{sec:setup}

\paragraph{Datasets and metrics.}
We evaluate RECON on four RGBT benchmarks.
On RGBT-Tiny~\cite{rgbttiny}, we follow the official SAFit protocol and report AP over five size bins (et/t/s/m/l), marking SAFit-based metrics with superscript $s$.
Overall AP$^{s}$ pools all instances and is therefore dominated by the et and t bins, which contain $83.4\%$ of the data.
On RGBTDronePerson~\cite{qfdet}, we report AP$_{50}$ over its tiny and small partitions.
FLIR-aligned~\cite{flir} and LLVIP~\cite{llvip} use standard COCO-style metrics.
All inputs are resized to $640\times640$.
The two tiny-object benchmarks are natively $640\times512$, so this upsamples rather than downsamples the input, and size-bin assignment follows the benchmark annotations in native image coordinates.

\paragraph{Implementation details.}
Our models are trained for 12 epochs using AdamW~\cite{adamw}, a batch size of 16, and weight decay $10^{-4}$.
The learning rate is $4\times10^{-4}$ for new parameters and $1\times10^{-5}$ for the backbones, reduced tenfold after epoch 8.
CoSFE uses $G=4$ frequency candidates per cell.
Table~\ref{tab:ablation} reports mean$\pm$std over five seeds.
The two endpoint placement variants are additionally repeated over five seeds, as reported in Sec.~\ref{sec:ablation}; all other ablation variants use one fixed seed.
The supplementary material includes code and trained models.

\subsection{Comparison with the State of the Art}
\label{sec:sota}

\paragraph{RGBT-Tiny (Table~\ref{tab:rgbttiny}).}
RECON reaches $48.2$ AP$^{s}$, exceeding the strongest previously reported multimodal result among the compared methods by $10.4$ points.
Because much of this headroom could be attributed to detector choice, we hold that factor fixed with a two-stream concatenation baseline that reaches $45.4$ AP$^{s}$ and itself exceeds all other methods listed in Table~\ref{tab:rgbttiny}.
The $2.8$-point margin of RECON over this baseline isolates the contribution of recovery and conversion, and a paired bootstrap over test-image sampling gives $p<0.001$ for that margin.
RECON also exceeds the strongest competing detector, a thermal RT-DETR reproduced by us, by $4.8$ points, and leads the et, t, and s bins by $4.4$, $7.2$, and $4.0$ over the best previously reported value in each column.

\begin{table}[t]
\centering
\small
\setlength{\tabcolsep}{4pt}
\begin{tabular}{@{}l|cccccc@{}}
\toprule
\multirow{2}{*}{Method} & \multicolumn{6}{c}{AP$_{50}$ by size bin} \\
\cmidrule(lr){2-7}
 & all & tiny & $t_1$ & $t_2$ & $t_3$ & small \\
\midrule
QueryDet$^\dagger$~\shortcite{querydet}     & 37.1 & 37.8 & 17.9 & 24.9 & 44.1 & 25.5 \\
FCOS w/ RFLA$^\dagger$~\shortcite{rfla}     & 38.2 & 39.5 & 25.9 & 30.9 & 44.3 & 25.3 \\
GFL~\shortcite{gfl2020}                     & 39.7 & 41.7 & 12.5 & 30.2 & 47.7 & 26.7 \\
\midrule
CFT~\shortcite{cft}               & 22.7 & 22.8 & 16.7 & 18.1 & 27.5 &  8.1 \\
TINet~\shortcite{tinet}           & 28.3 & 28.6 &  0.0 & 24.1 & 35.0 & {\textbf{35.0}} \\
C$^2$Former~\shortcite{c2former}  & 41.8 & 43.4 & 16.1 & 31.8 & 49.1 & 28.0 \\
IM-CMDet$^\dagger$~\shortcite{imcmdet2025} & 43.6 & 45.2 & 18.9 & 32.1 & 51.4 & 28.6 \\
QFDet$^\dagger$~\shortcite{qfdet} & 42.1 & 44.0 & 20.3 & 30.1 & 50.4 & 26.8 \\
QFDet$^{\dagger*}$~\shortcite{qfdet}       & 46.7 & 48.8 & 22.2 & 37.9 & 53.7 & 28.4 \\
COXNet$^\dagger$~\shortcite{coxnet}        & 45.6 & 47.2 & \underline{27.4} & 35.6 & 52.6 & 29.7 \\
COXNet$^{\dagger*}$~\shortcite{coxnet}     & {50.0} & {51.8} & 23.1 & {40.1} & {56.8} & {30.9} \\
\midrule
Dual RT-DETR (cat) & \underline{55.2} & \underline{56.7} & 21.6 & \underline{44.3} & \underline{62.2} & \underline{32.5} \\
\rowcolor{gray!12}
\textbf{RECON (ours)} & \textbf{57.4} & \textbf{58.0} & \textbf{28.5} & \textbf{49.1} & \textbf{62.4} & \textbf{35.0} \\
\bottomrule
\end{tabular}
\caption{{Comparison on the RGBTDronePerson test set.}
The tiny partition is the union of $t_1$, $t_2$, and $t_3$; all bin boundaries follow the benchmark definition.
The upper group adapts unimodal detectors to RGBT input.
$\dagger$ denotes a tiny-oriented design, and $*$ denotes the use of P2 to P6.}
\label{tab:droneperson}
\end{table}

\begin{table}[!h]
\centering
\small
\setlength{\tabcolsep}{1.2pt}
\begin{tabular}{@{}l|l|cc|ccc@{}}
\toprule
\multirow{2}{*}{Method} & \multirow{2}{*}{Backbone} & \multicolumn{2}{c|}{FLIR} & \multicolumn{3}{c}{LLVIP} \\
\cmidrule(lr){3-4}\cmidrule(l){5-7}
 & & AP$_{50}$ & AP & AP$_{50}$ & AP$_{75}$ & AP \\
\midrule
\multicolumn{7}{c}{\emph{Unimodal detectors (Thermal input)}}\\
\midrule
SSD~\shortcite{ssd}                 & VGG16 & 65.5 & 29.6 & 90.2 & --   & 53.5 \\
RetinaNet~\shortcite{retinanet}     & R50   & 66.1 & 31.5 & 94.8 & --   & 55.1 \\
Cascade R-CNN~\shortcite{cascadercnn} & R50 & 71.0 & 34.7 & 95.0 & --   & 56.8 \\
DDQ-DETR~\shortcite{ddq}            & R50   & 73.9 & 37.1 & 93.9 & 64.6 & 58.6 \\
Faster R-CNN~\shortcite{fasterrcnn} & R50   & 74.4 & 37.6 & 94.6 & 57.6 & 54.5 \\
DINO~\shortcite{dino}               & R50   & 80.6 & {44.8} & -- & -- & -- \\
\midrule
\multicolumn{7}{c}{\emph{Multimodal detectors (RGBT input)}}\\
\midrule
Halfway Fusion~\shortcite{halfway}  & VGG16 & 71.5 & 35.8 & 91.4 & --   & 55.1 \\
GAFF~\shortcite{gaff}               & R18   & 74.6 & 37.4 & 94.0 & 60.2 & 55.8 \\
ProbEn~\shortcite{proben}           & R50   & 75.5 & 37.9 & 93.4 & --   & 51.5 \\
ICAFusion~\shortcite{icafusion}     & CSPDarkNet & 79.2 & 41.4 & -- & -- & {64.3} \\
CSAA~\shortcite{csaa}               & R50   & 79.2 & 41.3 & 94.3 & 66.6 & 59.2 \\
UniRGB-IR~\shortcite{unirgbir}      & ViT-B & 81.4 & 44.1 & 96.1 & {72.2} & 63.2 \\
FD$^2$Net~\shortcite{fd2net}        & R50   & 82.9 & --   & {96.2} & 70.0 & -- \\
RSDet~\shortcite{rsdet}             & R50   & {83.9} & 43.8 & 95.8 & 70.4 & 61.3 \\
\midrule
Dual RT-DETR (cat) & R50 & \underline{84.4} & \underline{47.7} & \underline{97.3} & \underline{79.7} & \underline{68.6} \\
\rowcolor{gray!12}
\textbf{RECON (ours)}          & R50   & \textbf{86.1} & \textbf{49.4} & \textbf{97.8} & \textbf{81.5} & \textbf{69.8} \\
\bottomrule
\end{tabular}
\caption{{Comparison on the general-scale FLIR-aligned and LLVIP benchmarks} at $640\times640$ resolution.
Results for prior methods are quoted from published work.}
\label{tab:general}
\end{table}

\begin{figure*}[t]
\centering
\includegraphics[width=\textwidth]{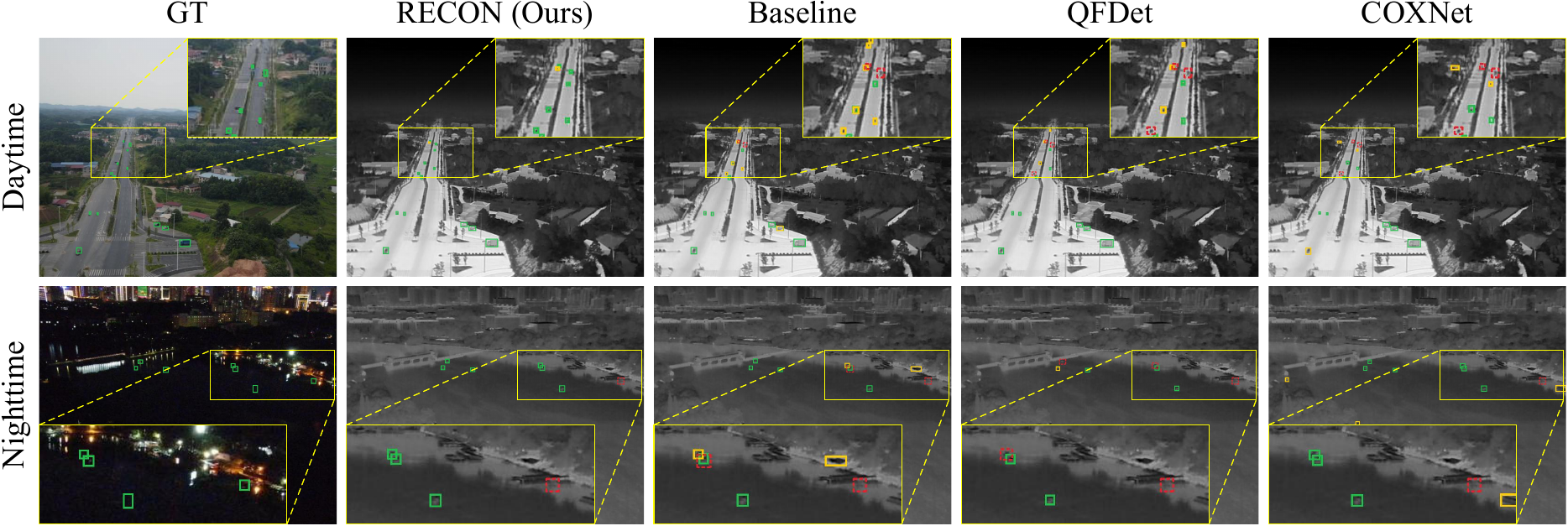}
\caption{{Qualitative comparison on RGBT-Tiny.}
The top and bottom rows show daytime and nighttime scenes.
The leftmost column displays ground truth on the visible frame; the remaining columns show detections on the thermal frame.
Green boxes denote matched detections, red boxes missed ground truths, and yellow boxes unmatched predictions.}
\label{fig:qual}
\end{figure*}

\paragraph{RGBTDronePerson (Table~\ref{tab:droneperson}).}
RECON retains three pyramid levels and achieves $57.4$ AP$_{50}$, exceeding the best published result by $7.4$ points.
It improves tiny AP$_{50}$ by $6.2$ points over the best reported result and the $t_1$/$t_2$/$t_3$ partitions by $1.1$/$9.0$/$5.6$ points, respectively, and reaches $35.0$ on the small partition, tying the best reported value.

\paragraph{General-scale benchmarks (Table~\ref{tab:general}).}
RECON leads every reported column on FLIR-aligned and LLVIP.
It obtains $86.1$ AP$_{50}$ and $49.4$ AP on FLIR-aligned, exceeding the best competing values by $2.2$ and $4.6$ points.
On LLVIP, it obtains $97.8$/$81.5$/$69.8$ on AP$_{50}$/AP$_{75}$/AP, improvements of $1.6$/$9.3$/$5.5$ points.
RECON achieves these results with a ResNet-50 backbone, surpassing UniRGB-IR built on ViT-B.
The margin over the same baseline is largest on the two tiny-dominated benchmarks, consistent with a mechanism that targets attenuated small-target evidence.

\subsection{Ablation Study}
\label{sec:ablation}

Table~\ref{tab:ablation} uses a five-seed baseline of $45.2$ AP$^{s}$, while Table~\ref{tab:cosfe_analysis} uses a single-seed baseline of $45.4$.

\begin{table}[t]
\centering
\small
\setlength{\tabcolsep}{4.0pt}
\begin{tabular}{ccc|cccc}
\toprule
\multicolumn{2}{c}{CoSFE} & \multirow{2}{*}{MARF} & \multirow{2}{*}{AP$^{s}$} & \multirow{2}{*}{AP$^{s}_{et}$} & \multirow{2}{*}{AP$^{s}_{t}$} & \multirow{2}{*}{AP$^{s}_{s}$} \\
\cmidrule(lr){1-2}
SSC & FSC & & & & & \\
\midrule
\xmark & \xmark & \xmark & 45.2{\scriptsize$\pm$0.2} & 34.6{\scriptsize$\pm$0.5} & 50.5{\scriptsize$\pm$0.6} & 65.3{\scriptsize$\pm$1.2} \\
\cmark & \xmark & \xmark & 46.2{\scriptsize$\pm$0.6} & 37.1{\scriptsize$\pm$1.0} & 49.2{\scriptsize$\pm$0.8} & 65.7{\scriptsize$\pm$1.1} \\
\xmark & \cmark & \xmark & 46.9{\scriptsize$\pm$0.4} & 37.2{\scriptsize$\pm$0.4} & 50.6{\scriptsize$\pm$0.4} & \textbf{67.2}{\scriptsize$\pm$1.3} \\
\cmark & \cmark & \xmark & 47.1{\scriptsize$\pm$0.1} & \textbf{37.5}{\scriptsize$\pm$0.4} & 51.1{\scriptsize$\pm$0.9} & 67.1{\scriptsize$\pm$0.6} \\
\xmark & \xmark & \cmark & 46.3{\scriptsize$\pm$0.5} & 36.1{\scriptsize$\pm$0.6} & 51.4{\scriptsize$\pm$0.1} & 65.2{\scriptsize$\pm$1.9} \\
\rowcolor{gray!12}
\cmark & \cmark & \cmark & \textbf{48.0}{\scriptsize$\pm$0.2} & 37.3{\scriptsize$\pm$0.2} & \textbf{53.5}{\scriptsize$\pm$0.5} & 67.1{\scriptsize$\pm$0.3} \\
\bottomrule
\end{tabular}
\caption{{Main ablation on RGBT-Tiny}, reported as mean$\pm$std over five training seeds.
SSC and FSC denote the spatial and frequency branches of CoSFE, and MARF is the conversion step.
We report the et, t, and s bins, which together account for about $98\%$ of test-set instances.}
\label{tab:ablation}
\end{table}

\paragraph{Recovery and conversion divide the work (Table~\ref{tab:ablation}).}
The two steps affect different parts of the size profile.
Recovery accounts for essentially all of the gain on the extremely-tiny and small bins, improving them by $2.9$ and $1.8$ points over the baseline.
The tiny bin behaves differently: recovery and conversion alone reach $51.1{\pm}0.9$ and $51.4{\pm}0.1$, gains of $0.6$ and $0.9$, whereas together they reach $53.5{\pm}0.5$, a gain of $3.0$ and more than three times what either reaches on its own.
The two steps are therefore complementary, and their interaction matters most on the bin that neither can move alone.
The same complementarity appears inside the recovery step.
Spatial selection alone improves et by $2.5$ but reduces t by $1.3$; adding frequency selection removes that trade-off, raising t above the baseline while retaining the gains on et and s.

\begin{table}[t]
\centering
\small
\setlength{\tabcolsep}{1.8pt}
\begin{tabular}{@{}l|rr|c|ccc@{}}
\toprule
\multirow{2}{*}{CoSFE Variant}
& \multirow{2}{*}{Params}
& \multirow{2}{*}{GFLOPs}
& \multirow{2}{*}{AP$^{s}$}
& \multicolumn{3}{c}{AP$^{s}$ by size} \\
\cmidrule(lr){5-7}
& & & & et & t & s \\
\midrule
\rowcolor{gray!12}
\textbf{RECON} (stages S1--S4)
& 102.1 & 329.6 & 48.2 & 37.2 & 54.1 & 66.9 \\
\midrule
\multicolumn{7}{@{}l}{\emph{Placement}} \\
\quad Stages S2--S4
& 101.8 & 313.3 & 46.0 & 36.5 & 49.3 & 67.9 \\
\quad Fusion points
& 101.8 & 313.3 & 45.8 & 36.3 & 49.1 & 65.7 \\
\midrule
\multicolumn{7}{@{}l}{\emph{Design}} \\
\quad w/o cross-modal
& 101.8 & 328.3 & 46.8 & 37.1 & 52.0 & 66.5 \\
\quad w/o spatial branch
& 99.7 & 322.6 & 47.1 & 37.0 & 51.5 & 66.3 \\
\quad w/o frequency branch
& 98.9 & 320.4 & 46.7 & 36.9 & 50.8 & 65.8 \\
\bottomrule
\end{tabular}
\caption{{CoSFE placement and design on RGBT-Tiny.}
Params in millions; GFLOPs at $640\times640$.
All variants retain MARF and share one training seed and schedule.}
\label{tab:cosfe_analysis}
\end{table}

\emph{Placement.}
All placement variants retain MARF.
Parameter-matched recovery at stages S1--S4 reaches $48.2$ AP$^{s}$, whereas relocating it to the three fusion points reaches $45.8$.
To locate that $2.4$-point gap, we remove the stride-4 stage and keep recovery only at S2--S4, which operates at exactly the strides the fusion points see ($/8$, $/16$, $/32$) at the same parameter and GFLOPs budget, and reaches a similar $46.0$.
Thus $2.2$ of the $2.4$ points arise from recovery at the stride-4 stage, which the three-level pyramid used here does not reach.
That stage adds only $0.35$M parameters but $16.3$ GFLOPs, since it operates at the highest resolution.
The gain therefore comes from intervening before the evidence has attenuated to the first fusion scale, rather than from backbone placement in itself.
Repeating the two endpoints over five seeds gives $48.0{\pm}0.2$ against $45.6{\pm}0.5$.

\emph{Cross-modal guidance.}
Replacing bimodal guidance $c_m$ with each stream's own feature reduces AP$^{s}$ from $48.2$ to $46.8$, including a $2.1$-point drop on t.
This verifies that joint conditioning, rather than stream-wise enhancement alone, is what the guidance feature contributes.

\emph{Dual-domain selection.}
Removing either branch and widening the remaining one to within $4\%$ of the full parameter count trails the full design by $1.1$ to $1.5$ AP$^{s}$ overall and by $2.6$ to $3.3$ AP$^{s}_{t}$.
The benefit of combining both domains therefore cannot be explained by parameter count alone.

\subsection{Qualitative Results}
\label{sec:qualitative}

Figure~\ref{fig:qual} compares RECON with the concatenation baseline, QFDet, and COXNet on daytime and nighttime scenes.
RECON detects several few-pixel targets missed by the competing methods; in the nighttime scene these targets are faint in the visible frame and apparent in thermal.

\section{Conclusion}
\label{sec:conclusion}

RECON separates feature recovery from modality contribution modeling, performing the former inside the backbone and the latter at feature merging points.
Controlled experiments show that recovery placement substantially affects the size-stratified improvement profile, with fusion-point recovery reducing AP$^{s}$ by $2.4$ points compared with backbone-stage recovery.
RECON achieves $48.2$ AP$^{s}$ on RGBT-Tiny and the best performance among the compared methods on four RGBT benchmarks with a ResNet-50 backbone, demonstrating the value of measurement-guided module placement.

\section*{Acknowledgments}
This work was supported by the Beijing Natural Science Foundation under Grant No. 4264132.


\bibliography{references}


\end{document}